\documentclass[conference]{IEEEtran}
\usepackage{times}

\usepackage[numbers]{natbib}
\usepackage{multicol}
\usepackage[bookmarks=true]{hyperref}
\usepackage{amsmath,amssymb,amsfonts}
\usepackage{algorithmic}
\usepackage{graphicx}
\usepackage{textcomp}
\usepackage{xcolor}
\newcommand{\ours}{NeuroSafeNav}
\usepackage{array}
\usepackage{booktabs}
\usepackage{multirow}
\usepackage{graphicx}
\usepackage[table]{xcolor}
\usepackage{amssymb}
\usepackage{tikz}
\usepackage{graphicx}
\usepackage{pgfplots}
\usepgfplotslibrary{groupplots}
\pgfplotsset{compat=1.18}

\usepackage{pgfplots}
\usepgfplotslibrary{groupplots}
\pgfplotsset{compat=1.18}

\usetikzlibrary{arrows.meta}
\usetikzlibrary{decorations.pathreplacing}

\begin{document}

\title{
\raisebox{-3pt}{
\includegraphics[height=16pt]{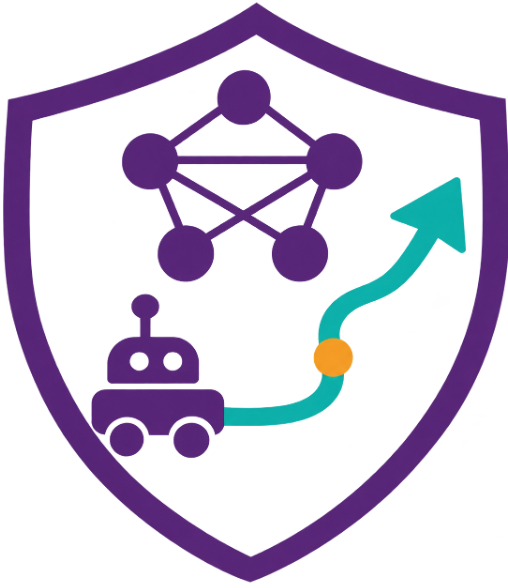}}
\LARGE \bf
\ours{}: Scene-Adaptive Neuro-Symbolic Navigation with Cascade Caching and Spatial Memory}


\author{
  \authorblockN{Simindokht Jahangard, Dinh Phung}
  \authorblockA{Department of Data Science and AI\\
  Faculty of Information Technology, Monash University\\
  Melbourne, Australia\\
  \texttt{simin.jahangard@monash.edu}, \texttt{dinh.phung@monash.edu}}
}



%

\maketitle

\begin{abstract}
Safe navigation is essential for robots to perform real-world tasks
while mitigating risks posed by environmental hazards.
Vision--language--action (VLA) models enable language-guided navigation,
and recent asynchronous architectures decouple semantic inference from
action generation to keep control responsive. Despite promising results, these models can
misidentify landmarks and struggle to estimate obstacle distances
and traversable space from partial observations. Repeated inference
on similar observations adds latency, while guidance can become
stale between updates as the scene changes. During execution,
a planned route can become blocked, and the robot may have
insufficient clearance to stop safely.
We introduce NeuroSafeNav, a scene-adaptive framework for
language-guided navigation. Neuro-Symbolic Scene Grounding
uses metric scene geometry to help the vision--language model locate
obstacles and identify traversable space. Multi-Tier Caching
and Spatial Memory reduces redundant inference by reusing motion plans
and semantic context, refreshes guidance on demand, and retains geometry
beyond the current field of view. Safety-Aware Replanning
computes detours or schedules waits within observed free space, while
a reflex shield checks clearance and stopping feasibility before each
motion command.
On DynaNav, NeuroSafeNav outperforms previous methods, achieving
a higher success rate, higher SPL, and a lower collision rate, while also recording lower latency.
\end{abstract}
    
\section{Introduction}
\label{sec:introduction}

Safe navigation is a core capability for physically embodied robots,
enabling them to execute tasks reliably in real-world environments
and make timely motion decisions while maintaining safety in the
presence of environmental hazards and minimizing the risk of harm
to the robot and its surroundings~\cite{hoy2015collisionfree,karwowski2024social}.

In recent years,
Vision--language--action (VLA) models use visual observations and
language instructions to generate navigation actions~\cite{uninavid2025,navila2025,omnivla2025}. Large pretrained models have also strengthened semantic reasoning for instruction-guided navigation: LM-Nav grounds language-model outputs in visual landmarks, while NavGPT reasons over visual observations and navigation history~\cite{shah2023lmnav,zhou2024navgpt}. More recent systems include ReasonNav, which uses VLM reasoning for human-like wayfinding, and Mobility VLA, which combines long-context VLM reasoning with a topological-graph-based navigation policy~\cite{chandaka2025humanlike,xu2025mobilityvla}. Other VLA navigation approaches explore unified embodied navigation, legged-robot navigation, and multimodal goal conditioning, as in Uni-NaVid, NaVILA, and OmniVLA~\cite{uninavid2025,navila2025,omnivla2025}. DualVLN separates high-level reasoning from faster action generation~\cite{dualvln2025}.
AsyncVLA and TIC-VLA address inference latency~\cite{hirose2026asyncvla,huang2026tic},
but safe execution still requires checking proposed motion against
persistent scene geometry and current robot state. Complementary approaches address asynchronous execution: AsyncShield balances VLA intent tracking with high-frequency LiDAR-based obstacle avoidance; Pace-and-Path Correction adjusts the timing and spatial offset of chunked actions; and SALSA post-trains VLA policies for safer social navigation~\cite{yang2026asyncshield,zhang2026dynamicsblindness,wang2026salsa}.

Together, these methods highlight the need to coordinate semantic reasoning, responsive action generation, and safety. They also leave room for inference-time systems that maintain metric scene memory and plan recovery routes using verified observations.
VLMs can hallucinate landmarks or misjudge traversability from incomplete
observations. Navigation history and topological maps may lack the current
metric geometry needed to assess local trajectories~\cite{zhou2024navgpt,xu2025mobilityvla}.
Fixed-rate VLM queries can waste computation in stable scenes and leave
semantic guidance outdated when obstacles move. Methods centred on
semantic reasoning and waypoint selection can also lack a dedicated
safety controller that checks obstacle clearance and stopping feasibility
before executing motion commands~\cite{zhou2024navgpt,chandaka2025humanlike}.

To address these challenges, we introduce \textbf{\ours{}}, a Scene-Adaptive framework for language-guided visual navigation in
dynamic environments. To reduce ambiguity about where obstacles are and
which areas the robot can traverse, \textit{Neuro-Symbolic Scene Grounding}
combines depth estimates with instance masks to estimate object ranges
and relative positions. It identifies observed free space through
ground-plane fitting and supplies structured object geometry to the VLM
to ground its interpretation of the instruction. To reduce redundant
inference and keep control responsive between VLM updates,
\textit{Multi-Tier Caching and Spatial Memory} reuses motion plans and
semantic context while refreshing the latter asynchronously as needed.
Its odometry-aligned memory retains obstacles and observed free space
beyond the current field of view, so recent observations remain
available for trajectory evaluation as the robot moves. To handle
routes blocked by obstacles or crossing pedestrians,
\textit{Safety-Aware Replanning} checks candidate trajectories against
static obstacles and predicted pedestrian occupancy. When progress stalls, it finds a detour or schedules a wait
within observed free space. A reflex shield checks clearance and
stopping feasibility, allowing the robot to slow or stop if the
selected route becomes unsafe during execution.
These extensions build on TIC-VLA~\cite{huang2026tic} at inference time
and require no additional training or fine-tuning.

The main contributions of this work are:

\begin{itemize}
    
    \item Grounding language-conditioned reasoning in metric neuro-symbolic scenes to reduce VLM errors.

    \item Multi-tier caching and spatial memory to reduce inference latency
    and retain out-of-view geometry.

    \item Design of a safety mechanism through closed-loop tracking and risk-aware shielding to prevent unsafe motion.
    
    \item Achieving the highest success rate and SPL and the lowest collision
    rate among the previous methods on DynaNav.

\end{itemize}

\section{Related Work}
\label{sec:related_work}

\noindent\textbf{Language-Guided Robot Navigation.}
Large pretrained models connect language instructions to visual
observations and navigation decisions. LM-Nav grounds language-model
outputs in visual landmarks, while NavGPT reasons over visual observations
and navigation history~\cite{shah2023lmnav,zhou2024navgpt}. ReasonNav uses
vision--language model (VLM) reasoning for human-like wayfinding, and
Mobility VLA combines long-context reasoning with topological
planning~\cite{chandaka2025humanlike,xu2025mobilityvla}. Vision--language--action
(VLA) models use multimodal inputs to generate navigation actions.
Uni-NaVid addresses unified embodied navigation, NaVILA targets legged
robots, and OmniVLA supports multimodal goal
conditioning~\cite{uninavid2025,navila2025,omnivla2025}.

Incomplete visual observations can lead to incorrect landmark or
traversability estimates. Navigation histories and topological maps
provide context for route selection, while local trajectory evaluation
also requires metric information about obstacles and observed free space.
NeuroSafeNav uses metric scene geometry to ground VLM reasoning and
retains observed geometry beyond the current field of view.

\noindent\textbf{Asynchronous Inference and Action Generation.}
DualVLN separates high-level reasoning from faster action
generation~\cite{dualvln2025}. AsyncVLA decouples remote semantic inference
from onboard action refinement, while TIC-VLA conditions action generation
on delayed semantic states and latency
information~\cite{hirose2026asyncvla,huang2026tic}. These designs allow
control to continue during semantic inference. Fixed-rate VLM queries can
repeat computation in stable scenes, and guidance can become outdated
between updates as the scene changes. NeuroSafeNav reuses motion plans
and semantic context and refreshes VLM guidance asynchronously on demand.

\noindent\textbf{Safe Execution in Dynamic Environments.}
AsyncShield combines VLA intent tracking with high-frequency LiDAR-based
obstacle avoidance~\cite{yang2026asyncshield}. Pace-and-Path Correction
adjusts timing and spatial offsets of action chunks. SALSA
post-trains VLA policies for safer social
navigation~\cite{zhang2026dynamicsblindness,wang2026salsa}.

\section{Method}
\label{sec:method}
\begin{figure*}[t]
\centering
\includegraphics[width=\linewidth]{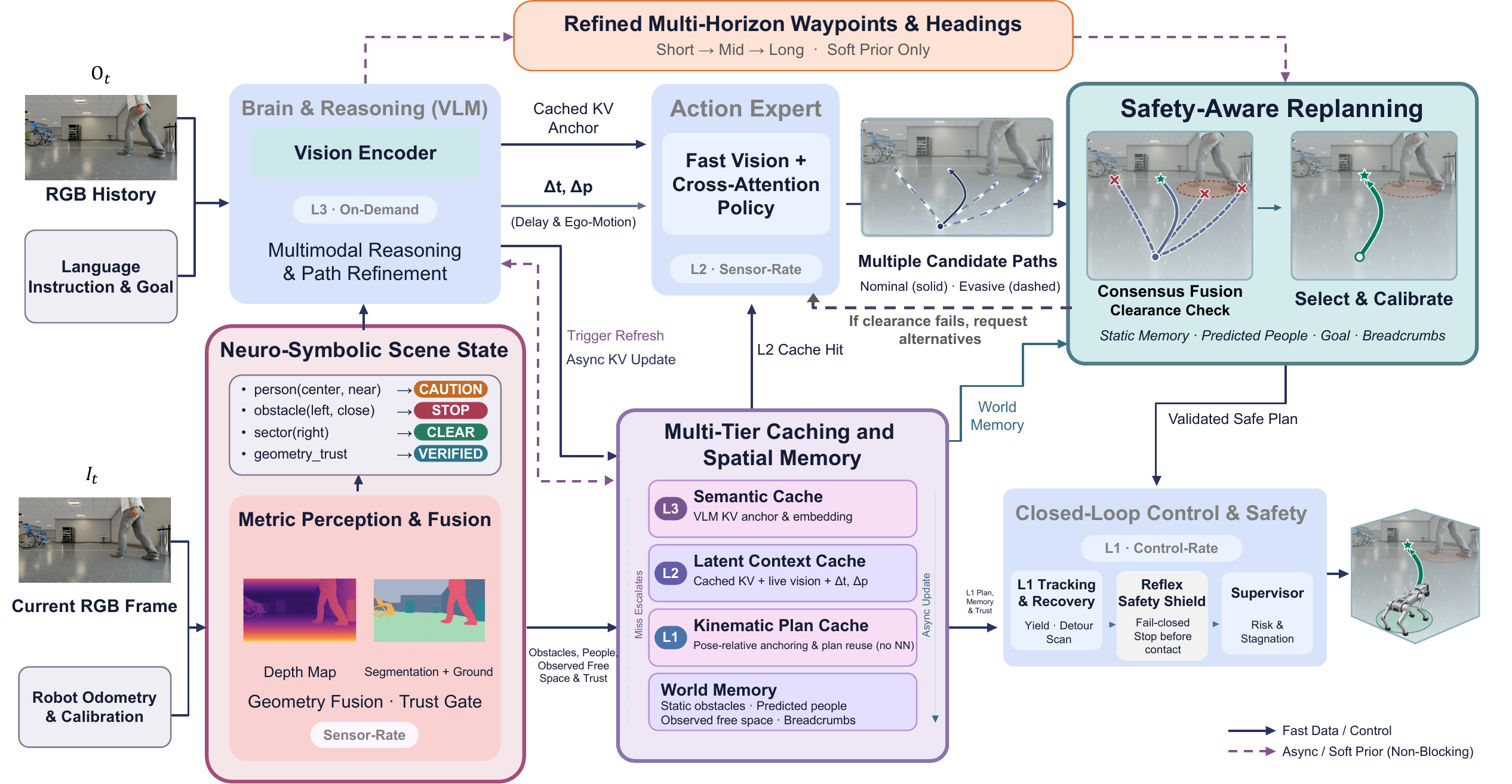}
\vspace{-1.5em}
\caption{
Overview of \textbf{\ours{}}.
\textit{Neuro-Symbolic Scene Grounding} fuses depth and segmentation
to produce metric observations and symbolic scene facts.
\textit{Multi-Tier Caching and Spatial Memory} reuses plans and VLM
context while retaining obstacles and observed free space.
\textit{Safety-Aware Replanning} checks the nominal path, requests
alternatives when clearance fails, and passes the selected path to
closed-loop control with a reflex shield.
}
\label{fig:framework}
\vspace{-1em}
\end{figure*}

\ours{} enables a mobile robot to follow natural-language
instructions and adapt to scene changes. As shown in
Fig.~\ref{fig:framework}, the VLM processes the RGB history $O_t$
and instruction $\ell$ at each semantic update. In parallel,
\textit{Neuro-Symbolic Scene Grounding} uses the current frame
$I_t$ and camera calibration to fuse depth and instance segmentation
into metric observations and symbolic facts that can inform the VLM.
\textit{Multi-Tier Caching and Spatial Memory} reuses semantic
context and motion plans, refreshes VLM guidance on demand, and
uses odometry to retain obstacles and observed free space in a
common world frame. \textit{Safety-Aware Replanning} checks
trajectories against static obstacles and predicted pedestrian
occupancy and plans a detour or wait when progress is blocked.
A closed-loop controller tracks the selected path, while a reflex
shield checks clearance and stopping feasibility before each
motion command. The framework builds on TIC-VLA~\cite{huang2026tic}
and operates at inference time without additional training or
fine-tuning.

\subsection{Neuro-Symbolic Scene Grounding}
\label{sec:neuro_symbolic}

As shown in Fig.~\ref{fig:framework}, this module first extracts
metric geometry from the current RGB frame and then converts the
fused observations into a structured scene state.

\noindent\textbf{Metric Perception and Fusion.}
The module processes the current RGB frame $I_t$ at time $t$ through
two branches. The \emph{depth branch} uses YOLO to estimate
a dense depth map $D_t^{\mathrm{raw}}$. For each geometry-grid location
$\mathbf{u}=(u,v)^{\mathsf T}$, we min-pool over the corresponding
window $\Omega(\mathbf{u})$ of raw depth pixels to preserve thin,
nearby structures.
\[
D_t(\mathbf{u}) =
\min_{\mathbf{u}' \in \Omega(\mathbf{u})}
D_t^{\mathrm{raw}}(\mathbf{u}').
\]
The \emph{segmentation and ground branch} extracts $N_t$ instance
masks, where $M_{t,n}$ and $c_n$ denote the mask and class label of
instance $n$, respectively. To separate the ground from obstacles,
we back-project pixels with valid depth using the calibrated camera
intrinsics $\mathbf{K}_c$ and fit a floor plane with RANSAC.
\begin{equation}
\begin{aligned}
\mathbf{x}_t^c(\mathbf{u})
    &= D_t(\mathbf{u})\,\mathbf{K}_c^{-1}[u,v,1]^{\mathsf T},\\
h_t(\mathbf{u})
    &= \mathbf{n}_t^{\mathsf T}\mathbf{x}_t^c(\mathbf{u}) + b_t,\\
\mathbf{x}_t^b(\mathbf{u})
    &= R_z(\psi_c)[x_t^g(\mathbf{u}),y_t^g(\mathbf{u})]^{\mathsf T}
       + \mathbf{t}_c .
\end{aligned}
\end{equation}
Here, $\mathbf{x}_t^c$ is the point in camera coordinates,
$\mathbf{n}_t$ is the upward-facing unit floor normal, and $b_t$
is the plane offset. The signed floor-relative height is $h_t$.
The coordinates $x_t^g$ and $y_t^g$ are the forward and lateral
coordinates after projection onto the floor plane. The calibrated
yaw rotation $R_z(\psi_c)$ and planar translation $\mathbf{t}_c$
express the projected point $\mathbf{x}_t^b$ in the robot frame.

Let $\mathcal{U}_t$ be the set of pixels with valid depth,
$M_t=\bigcup_{n=1}^{N_t} M_{t,n}$ the union of instance masks, and
$[h_{\min},h_{\max}]$ the range of obstacle heights relevant to
the robot. We use the ground tolerance
$\tau_t(\mathbf{u})=\tau_g(x_t^g(\mathbf{u}))$, where
$\tau_g(x)=\tau_0+\tau_1 x$, $\tau_0$ is the baseline tolerance,
and $\tau_1$ is its rate of increase with forward distance $x$.
We identify observed floor pixels $G_t$ and geometric obstacle
pixels $O_t^{\mathrm{geo}}$ as
\begin{equation}
\begin{aligned}
G_t
&= \{\mathbf{u}\in\mathcal{U}_t :
      |h_t(\mathbf{u})|\leq\tau_t(\mathbf{u})\},\\
O_t^{\mathrm{geo}}
&= \{\mathbf{u}\in\mathcal{U}_t\setminus M_t :
      h_t(\mathbf{u})\in
      [\max\{h_{\min},\tau_t(\mathbf{u})\},h_{\max}]\}.
\end{aligned}
\end{equation}
Within each instance mask, we estimate the object range $r_{t,n}$
from a low quantile of the valid back-projected distances from the
camera origin. We estimate its planar position from the median
position of the nearest samples and group the pixels in
$O_t^{\mathrm{geo}}$ into class-agnostic obstacles.
A trust gate checks depth coverage, segmentation validity, and
camera calibration.
\begin{equation}
\gamma_t =
\mathbb{I}[\nu_{\mathrm{cov}}(D_t) \geq \nu_{\min}]
\,\gamma_t^{\mathrm{seg}}\gamma_t^{\mathrm{cal}}.
\end{equation}
Here, $\mathbb{I}[\cdot]$ is the indicator function,
$\nu_{\mathrm{cov}}(D_t)$ is the fraction of valid depth pixels,
and $\nu_{\min}$ is the minimum required coverage. The binary
flags $\gamma_t^{\mathrm{seg}}$ and $\gamma_t^{\mathrm{cal}}$
indicate valid segmentation and calibration, respectively.
Frames with $\gamma_t=1$ supply static or unclassified obstacle
points $\mathcal{P}_t^{\mathrm{stat}}$ and pedestrian points
$\mathcal{P}_t^{\mathrm{ped}}$ to spatial memory. The points
corresponding to $G_t$ provide free-space evidence only when
the floor fit succeeds.

\noindent\textbf{Neuro-Symbolic Scene State.}
We convert the fused instances and class-agnostic obstacles into
a structured state with $N_t^{\mathrm{obj}}$ object entries.
\begin{equation}
\mathcal{S}_t^{\mathrm{ns}} =
\{(c_n,r_{t,n},\varsigma_{t,n},\alpha_{t,n},q_{t,n})\}
_{n=1}^{N_t^{\mathrm{obj}}}
\cup \{\gamma_t\}.
\end{equation}
Each entry records a class label $c_n$ (or a generic obstacle
label for class-agnostic detections), metric range $r_{t,n}$,
lateral sector $\varsigma_{t,n}\in
\{\mathrm{left},\mathrm{center},\mathrm{right}\}$, safety status
$\alpha_{t,n}$, and confidence $q_{t,n}$ based on the number of
valid depth samples. Class-dependent range thresholds assign
\texttt{STOP}, \texttt{CAUTION}, or \texttt{CLEAR}, with larger
thresholds for pedestrians. Objects with insufficient valid range
measurements receive \texttt{UNKNOWN}. For example, a nearby
pedestrian in the center sector can be represented as
\texttt{person(center, near)} with status \texttt{CAUTION}.
The scene state can be serialized to condition the VLM at semantic
refresh, while the metric observations update spatial memory and
support trajectory safety checks.
\subsection{Multi-Tier Caching and Spatial Memory}
\label{sec:cache_memory}

As shown in Fig.~\ref{fig:framework}, NeuroSafeNav reuses motion
plans and VLM context at different rates and maintains trusted
world-frame observations for trajectory evaluation and recovery.

\noindent\textbf{Three-Tier Cascade Cache.}
Each completed VLM pass installs a semantic anchor
$A_\tau=(K_\tau,e_\tau,\tau,\ell)$, containing the cached key--value
state $K_\tau$, visual embedding $e_\tau$, capture time $\tau$, and
navigation instruction $\ell$. Double buffering keeps the latest
completed anchor available to the Action Expert (AE) during refresh.

\noindent\emph{Tier 1: Kinematic Plan Cache (Control Rate).}
For a valid cached plan computed at $t_p$, odometry re-expresses
each waypoint $\mathbf{w}_{t_p,k}$ in the current robot frame:
\[
\mathbf{w}_{t,k}^{\mathrm{reuse}}
= p_t^{-1}\circ p_{t_p}\circ\mathbf{w}_{t_p,k},
\]
where $p_t$ and $p_{t_p}$ are the current and plan-time robot-to-world
poses, and $\circ$ denotes rigid-transform composition or
application. We discard waypoints behind the robot. Each reuse
bypasses an AE forward pass, while control-rate safety checks
still apply.

\noindent\emph{Tier 2: Latent Context Cache (Camera Rate).}
When invoked, AE proposes nominal waypoints from current visual
features, cached VLM context, relative ego-motion, and anchor age:

\begin{equation}
\begin{aligned}
\widehat{\mathcal{W}}_t^{\mathrm{nom}}
  &= \pi_\theta\bigl(E(I_t),K_\tau,
      \bar{\mathbf{s}}_{t\mid\tau},\Delta t_{\tau t}\bigr),\\
\bar{\mathbf{s}}_{t\mid\tau}
  &= (v_t,\Delta x_{\tau t},\Delta y_{\tau t}),
\qquad \Delta t_{\tau t}=t-\tau .
\end{aligned}
\end{equation}
Here, $\pi_\theta$ is the AE policy, $E(I_t)$ encodes the current
RGB frame, $v_t$ is robot speed, and
$(\Delta x_{\tau t},\Delta y_{\tau t})$ is odometric displacement
since anchor capture.

\noindent\emph{Tier 3: Semantic Cache (On-Demand Refresh).}
The VLM asynchronously builds a new anchor from recent RGB frames,
$\ell$, and the neuro-symbolic state
$\mathcal{S}_t^{\mathrm{ns}}$. Impending expiry, viewpoint change,
or disagreement among AE proposals triggers refresh:
\begin{equation}
\label{eq:refresh_trigger}
\begin{aligned}
\Phi_{\mathrm{ref}}(t)
={}& \mathbb{I}[\Delta t_{\tau t}\geq
       T_{\mathrm{cap}}-\hat{\tau}_{\mathrm{vlm}}]\\
 &{}\lor\mathbb{I}[\cos(e_t,e_\tau)<\eta_{\mathrm{vis}}]\\
 &{}\lor\mathbb{I}[\delta_t>\delta_{\mathrm{hard}}
             \lor \bar{\delta}_t>\delta_{\mathrm{soft}}].
\end{aligned}
\end{equation}
The estimated VLM latency $\hat{\tau}_{\mathrm{vlm}}$ starts
refresh ahead of the anchor age limit $T_{\mathrm{cap}}$, which
decreases under elevated risk or large heading changes.
$\eta_{\mathrm{vis}}$ thresholds cosine similarity between the
current embedding $e_t$ and anchor embedding $e_\tau$.
The thresholds $\delta_{\mathrm{hard}}$ and $\delta_{\mathrm{soft}}$
apply to instantaneous and smoothed disagreement
$\delta_t$ and $\bar{\delta}_t$ with earlier, time-aligned AE proposals.

\noindent\textbf{World-Frame Spatial Memory.}
Odometry maps trusted observations into four world-frame layers
that persist beyond the current camera view.

\noindent\emph{Static Obstacles ($\mathcal{M}^{\mathrm{stat}}_t$).}
Matching point $q$ increments its confirmation count
$n_q^+$ and resets its miss count $n_q^-$. Only in-frustum misses
increment $n_q^-$. Points enter safety checks at
$n_q^+\geq n_{\min}^+$ and expire at $n_q^-\geq n_{\max}^-$
or beyond age or distance limits. We exclude
observations near pedestrian trails.

\noindent\emph{Pedestrians ($\mathcal{M}^{\mathrm{ped}}_t$).}
We cluster pedestrian points, associate them with tracks via
nearest-neighbour gating, and estimate velocities by regression.
Stationary pedestrians remain tracked. For pedestrian $i$ at
$\mathbf{x}_i$ with estimated velocity $\hat{\mathbf{v}}_i$,
we predict over horizon $\Delta t$:
\begin{equation}
\begin{aligned}
\hat{\mathbf{x}}_i(t+\Delta t)
  &= \mathbf{x}_i+\hat{\mathbf{v}}_i\min(\Delta t,\tau_{\mathrm{cv}}),\\
\sigma_i(\Delta t)
  &= \operatorname{clip}\bigl(
       a_i(\Delta t)+\beta_2[\Delta t-\tau_{\mathrm{cv}}]_+,
       \sigma_{\min},\sigma_{\max}\bigr),\\
a_i(\Delta t)
  &= \max\{\sigma_0,Q_{\rho_\sigma}(E_i)+\beta_1\sqrt{\Delta t}\}.
\end{aligned}
\end{equation}
Here, $\tau_{\mathrm{cv}}$ caps constant-velocity extrapolation.
The uncertainty radius $\sigma_i$ uses the $\rho_\sigma$-quantile
$Q_{\rho_\sigma}(E_i)$ of recent one-step residuals $E_i$ and
baseline radius $\sigma_0$. The coefficients $\beta_1$ and
$\beta_2$ govern uncertainty growth, $[\cdot]_+$ denotes the
positive part, and $\sigma_{\min}$ and $\sigma_{\max}$ bound
the radius.

\noindent\emph{Observed Free Space ($\mathcal{M}^{\mathrm{free}}_t$).}
A sliding window stores world-frame floor points from $G_t$
when the frame is trusted and the ground fit succeeds.
Unobserved regions remain unknown.

\noindent\emph{Revisitation ($\mathcal{M}^{\mathrm{visit}}_t$).}
Visit counts $N_{\mathrm{vis}}$ in a coarse world-frame grid
increase faster when progress stalls. For trajectory $\mathcal{W}$
with $|\mathcal{W}|$ waypoints, we penalize visits above $N_0$:
\begin{equation}
C_{\mathrm{revisit}}(\mathcal{W}) =
\frac{1}{|\mathcal{W}|}
\sum_{\mathbf{w}\in\mathcal{W}}
[N_{\mathrm{vis}}(c(\mathbf{w}))-N_0]_+ ,
\end{equation}
where $c(\mathbf{w})$ is the cell containing waypoint $\mathbf{w}$.
This cost discourages repeated traversal during candidate ranking
and recovery-target selection.

\subsection{Safety-Aware Replanning and Closed-Loop Control}
\label{sec:safety_replanning}

As shown in Fig.~\ref{fig:framework}, spatial memory guides
trajectory evaluation and recovery, while a predictive reflex
shield checks each motion command during closed-loop tracking.

\noindent\textbf{Consensus Fusion and Selective Arbitration.}
Using odometry and timestamps, we align recent AE proposals
$\widetilde{\mathcal{W}}_j$ to the current robot frame and time,
then fuse them with the latest nominal proposal
$\widehat{\mathcal{W}}_t^{\mathrm{nom}}$:
\begin{equation}
\begin{aligned}
\mathcal{W}_t^{\mathrm{fus}}[k]
  &= \frac{\widehat{\mathcal{W}}_t^{\mathrm{nom}}[k]
       + \sum_j w_j\widetilde{\mathcal{W}}_j[k]}
       {1+\sum_j w_j},\\
w_j
  &= \alpha_j\exp(-\delta_j^2/\sigma_c^2)
       \mathbb{I}[\delta_j\leq\delta_{\mathrm{gate}}].
\end{aligned}
\end{equation}
$k$ indexes aligned waypoints, $\alpha_j$ weights recent
proposals more strongly, and $\delta_j$ measures disagreement
with the initial segment of the latest proposal. The scale
$\sigma_c$ sets sensitivity to disagreement, and
$\delta_{\mathrm{gate}}$ sets the acceptance threshold.

We check the fused trajectory against static obstacles in
$\mathcal{M}_t^{\mathrm{stat}}$ and pedestrian forecasts from
$\mathcal{M}_t^{\mathrm{ped}}$. A clearance violation triggers
a batched AE pass that generates $K$ alternatives by varying
the motion inputs with $E(I_t)$ and $K_\tau$ fixed. We rank
alternatives by clearance, deviation from the fused path, goal
alignment, curvature smoothness, and revisitation cost
$C_{\mathrm{revisit}}$. The selected path rejoins the nominal
trajectory beyond the safety-check horizon when a safe rejoin
is available.

\noindent\textbf{Observed-Space, Space--Time Recovery.}
Sustained braking, plan exhaustion, or stalled progress triggers
space--time A* in
$\mathcal{F}_{\mathrm{trav}}=
\mathcal{F}_{\mathrm{gnd}}\setminus\mathcal{F}_{\mathrm{occ}}$.
Here, $\mathcal{F}_{\mathrm{gnd}}$ contains observed floor cells
from $\mathcal{M}_t^{\mathrm{free}}$, and
$\mathcal{F}_{\mathrm{occ}}$ contains footprint-inflated static
obstacle cells from $\mathcal{M}_t^{\mathrm{stat}}$.

A state $s=(i,j,k)$ represents cell $(i,j)$ at arrival time
$t_k=t_0+k\Delta\tau$, where $t_0$ is the search start,
$\Delta\tau$ is the time step, and $k\Delta\tau\leq T_{\mathrm{hor}}$
bounds the search horizon. Eight-connected moves advance time
according to traversal speed $v_r$, while a wait advances one
step in place. Pedestrian $a$ defines an exclusion disc centered
at $\hat{\mathbf{x}}_a(t_k)$ with radius
\begin{equation}
\begin{aligned}
R_a(t_k)
={}& r_{\mathrm{rob}}+r_{\mathrm{ped}}+m_{\mathrm{dyn}}
     +\beta_g\sqrt{\tau_k}\\
 &{}+\beta_{\mathrm{post}}[\tau_k-\tau_{\mathrm{cv}}]_+
     +\sigma_a(\Delta t_{a,k}).
\end{aligned}
\end{equation}
Here, $r_{\mathrm{rob}}$ and $r_{\mathrm{ped}}$ are the robot and
pedestrian radii, $m_{\mathrm{dyn}}$ is a base clearance margin,
and $\beta_g$ and $\beta_{\mathrm{post}}$ increase the margin
with elapsed search time $\tau_k=t_k-t_0$.
$\sigma_a(\Delta t_{a,k})$ is the forecast uncertainty at $t_k$,
where $\Delta t_{a,k}$ is measured from the latest track update.
Transitions must end in $\mathcal{F}_{\mathrm{trav}}$ and avoid
the discs at all interpolated space--time samples.

A* uses a bounded node budget, a Euclidean heuristic, and a
transition cost of travel distance plus $\lambda_w$ for a wait.
We rank routes to downstream AE waypoints or the local goal by
length, delay, and revisitation cost. If these targets are
unreachable, the robot can move to a reachable observed-free
frontier and perform a bounded yaw scan. Routes are revalidated
against updated memory during execution.

\noindent\textbf{Closed-Loop Tracking and Predictive Reflex Shield.}
A pose-aware pure-pursuit controller~\citep{coulter1992implementation}
tracks the selected path to produce the nominal linear and angular
command $\boldsymbol{\nu}_{\mathrm{nom}}=(v_{\mathrm{nom}},
\omega_{\mathrm{nom}})$. At each control step, the shield rolls
out nearby commands $\boldsymbol{\nu}=(v,\omega)$, including
in-place pivots, under unicycle dynamics over horizon $T_H$.
Let $\mathbf{f}_{m,k}$ be the center of footprint circle $m$
of radius $r_f$ at rollout time $t_k$. Clearance is
\begin{equation}
\begin{aligned}
c_k^{\mathrm{stat}}
  &= \min_{m,q}
     \bigl(\|\mathbf{f}_{m,k}-q\|-r_f-m_s\bigr),\\
c_k^{\mathrm{ped}}
  &= \min_{m,a}
     \bigl(\|\mathbf{f}_{m,k}-\hat{\mathbf{x}}_a(t_k)\|
           -r_f-\rho_{a,k}\bigr),
\end{aligned}
\end{equation}
where $q\in\mathcal{M}_t^{\mathrm{stat}}$, $m_s$ is the static
margin, and $\rho_{a,k}=r_{\mathrm{ped}}+m_d+\sigma_a(\Delta t_{a,k})$
inflates the pedestrian radius by dynamic margin $m_d$ and
forecast uncertainty.

With $c_k=\min(c_k^{\mathrm{stat}},c_k^{\mathrm{ped}})$ and current
clearance $c_0$, $t_{\mathrm{hit}}(\boldsymbol{\nu})$ is the first
rollout time when $c_k<\min(0,c_0-\epsilon_0)$, where $\epsilon_0$
allows limited clearance variation during escape from overlap.
A command is admissible if
$t_{\mathrm{hit}}(\boldsymbol{\nu})>t_{\mathrm{brake}}$, with
\begin{equation}
t_{\mathrm{brake}} =
\begin{cases}
\bar v/a_{\mathrm{dec}}+\tau_{\mathrm{react}}, & v>v_\epsilon,\\
\tau_{\mathrm{piv}}, & v\leq v_\epsilon .
\end{cases}
\end{equation}
$\bar v=\max(v,|v_{\mathrm{now}}|)$, with $v_{\mathrm{now}}$
the measured speed, $a_{\mathrm{dec}}$ the braking deceleration,
and $\tau_{\mathrm{react}}$ the reaction delay. For near-zero
translation ($v\leq v_\epsilon$), $\tau_{\mathrm{piv}}$ sets the
minimum clearance time.

The shield ranks admissible commands by proximity to nominal
motion, predicted clearance, and smoothness. It reduces desired
speed as risk rises and limits command changes. If no command is
admissible, it selects a maximum-clearance escape during overlap
and commands a stop otherwise.

\noindent\textbf{Supervision and Fail-Closed Control.}
The supervisor uses the nominal command's predicted violation
time to select \emph{cruise}, \emph{caution}, or \emph{evade}.
Higher risk reduces $T_{\mathrm{cap}}$ in~\eqref{eq:refresh_trigger}
for earlier VLM refresh. Stalls update revisitation memory.
Untrusted ($\gamma_t=0$) or stale geometry suppresses
translation ($v=0$). After a hold, a bounded, slow in-place
rotation can reacquire observations following a recoverable
sensing failure.
\section{Experiments}
\label{sec:experiment}
\definecolor{singlepathpink}{RGB}{252,228,236}
\definecolor{candidatepurple}{RGB}{237,231,246}
\definecolor{srfnvpurple}{RGB}{218,198,235}





\begin{table}[!b]
\vspace{-1em}
\caption{
DynaNav results on tes tset (NE in m, others in \%). Per metric, \textbf{best}
and \underline{second-best}.}
\label{tab:dynanav}
\vspace{-1em}
\centering

\small
\setlength{\tabcolsep}{7.5pt}
\renewcommand{\arraystretch}{1.1}

\begin{tabular}{
    @{}
    >{\raggedright\arraybackslash}p{1.16in}
    cccc
    @{}
}
\toprule
Method
& NE$\downarrow$
& SR$\uparrow$
& SPL$\uparrow$
& CR$\downarrow$ \\
\midrule
\rowcolor{candidatepurple}
\multicolumn{5}{@{}l}{\emph{Vision-language navigation methods}} \\
Uni-NaVid & 15.90 & 22.35 & 19.61 & 49.41 \\
NaVILA    & 17.20 & 28.24 & 25.51 & 48.24 \\
DualVLN   & 16.45 & 30.59 & 27.82 & 47.06 \\
OmniVLA   & 16.53 & 31.76 & 28.33 & 49.41 \\
MobileVLA & 16.09 & 32.94 & 30.31 & 45.88 \\
\midrule
\rowcolor{srfnvpurple}
\multicolumn{5}{@{}l}{\emph{TIC-VLA variants}} \\
TIC-VLA (Sync.)     & 16.31 & 32.94 & 29.64 & 41.18 \\
TIC-VLA (no RL)     & 10.85 & 47.06 & 42.41 & 34.12 \\
TIC-VLA (published) & \textbf{10.55} & \underline{55.29}
                    & \underline{50.29} & \underline{28.24} \\
TIC-VLA (our rerun) & \textemdash & 52.9 & 46.8 & 37.6 \\
\midrule
\textbf{\ours{}} & \underline{10.58} & \textbf{58.3}
                 & \textbf{52.3} & \textbf{20.2} \\
\bottomrule
\end{tabular}

\par\smallskip
{\footnotesize\raggedright
 A dash indicates that mean NE was unavailable because
episode 57 logged an invalid navigation error.\par}
\vspace{-1em}
\end{table}
\noindent\textbf{Experimental Setup.}
We evaluate NeuroSafeNav in simulation on DynaNav with three NVIDIA GeForce RTX 4090 GPUs.
All proposed
components operate at inference time without additional training or
fine-tuning. We report NE, SR, SPL, and CR, following the evaluation
protocol of~\cite{huang2026tic}.
\subsection{Comparison with Other Methods on DynaNav}
As shown in Table~\ref{tab:dynanav}, NeuroSafeNav achieves the
highest SR and SPL and the lowest CR among the evaluated methods.
Compared with the published TIC-VLA results, NeuroSafeNav improves
SR from $55.29\%$ to $58.3\%$ and SPL from $50.29\%$ to $52.3\%$,
while reducing CR from $28.24\%$ to $20.2\%$. Mean NE remains
similar ($10.58$\,m versus $10.55$\,m). The lower CR is consistent
with the use of depth-based scene grounding and predictive safety
checks to detect and avoid obstacles. Replanning when the nominal
path is blocked can help the robot resume progress toward the goal,
which may contribute to the higher SR and SPL.
\subsection{Inference Workload and Logged Latency}

\begin{figure}[!t]
    \centering
    \definecolor{ticvlaBlue}{HTML}{46637D}
    \definecolor{neuroPurple}{HTML}{8B3F83}

    {\fontsize{9}{10}\selectfont
        \textcolor{ticvlaBlue}{\rule{1em}{0.6em}}\,TIC-VLA
        \quad
        \textcolor{neuroPurple}{\rule{1em}{0.6em}}\,NeuroSafeNav
        \par
    }
    \vspace{2pt}

    \resizebox{\columnwidth}{!}{%
        \begin{tikzpicture}
        \begin{groupplot}[
            group style={group size=1 by 2, vertical sep=1.15cm},
            scale only axis,
            width=0.88\columnwidth,
            ymin=-0.43, ymax=2.48,
            ytick={0,1,2},
            yticklabels={CP,AE,VLM},
            axis lines=left,
            axis line style={black!40},
            tick style={draw=none},
            tick label style={font=\fontsize{9}{10}\selectfont},
            xlabel style={font=\fontsize{9}{10}\selectfont},
            xmajorgrids,
            major grid style={black!12},
            point meta=explicit symbolic,
            nodes near coords={\pgfplotspointmeta},
            every node near coord/.append style={
                font=\fontsize{8.5}{10}\selectfont,
                anchor=west,
                xshift=2pt
            }
        ]

        \nextgroupplot[
            xbar,
            height=3.5cm,
            bar width=7.5pt,
            xmin=0, xmax=750,
            xtick={0,200,400,600},
            xlabel={Mean count per episode}
        ]
            \addplot[fill=ticvlaBlue, draw=none, bar shift=0pt]
                coordinates {
                    (24.94,2.17) [24.94]
                    (601.71,1.17) [601.71]
                };
            \addplot[fill=neuroPurple, draw=none, bar shift=0pt]
                coordinates {
                    (14.47,1.83) [14.47]
                    (102.06,0.83) [102.06]
                    (161.12,0) [161.12]
                };

        \nextgroupplot[
            height=2.15cm,
            xmin=-4, xmax=130,
            xtick={0,25,50,75,100},
            xticklabels={0\%,25\%,50\%,75\%,100\%},
            xlabel={Latency relative to TIC-VLA (\%)}
        ]
            \addplot[only marks, mark=square*, mark size=2.4pt, ticvlaBlue]
                coordinates {
                    (100,2.20) [100\%]
                    (100,1.20) [100\%]
                };
            \addplot[only marks, mark=*, mark size=2.4pt, neuroPurple]
                coordinates {
                    (92.72323,1.80) [92.7\%]
                    (11.96918,0.80) [12.0\%]
                    (0.7220686,0) [0.72\%]
                };

        \end{groupplot}
        \end{tikzpicture}%
    }

    \caption{Inference workload and latency on DynaNav episodes
    completed by both methods. \textbf{Top.} Mean VLM calls, AE
    calls, and cached-plan (CP) reuses per episode.
    \textbf{Bottom.} Mean logged latency relative to the corresponding
    TIC-VLA baseline. CP latency is relative to TIC-VLA AE latency.}
    \vspace{-1em}
    \label{fig:inference_cost}
    \vspace{-1em}
\end{figure}
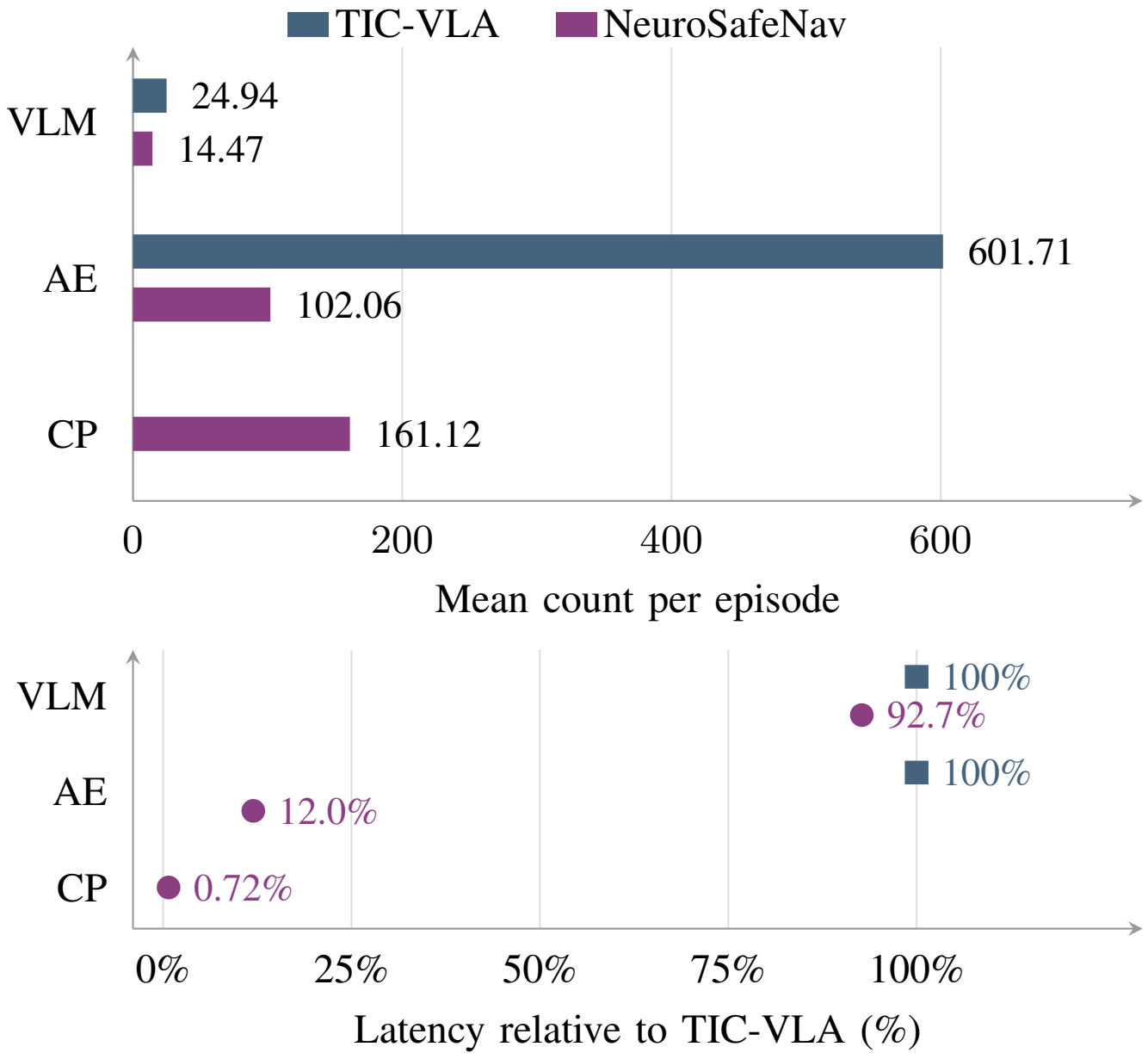

\noindent\textbf{Model invocations.}
The top panel of Fig.~\ref{fig:inference_cost} reports mean counts
per episode across 17 DynaNav episodes completed by both methods.
We selected these episodes to cover a range of indoor and outdoor
environments in DynaNav. Compared with TIC-VLA, NeuroSafeNav reduces
VLM calls from 24.94 to 14.47 (42.0\%) and Action Expert (AE)
forward passes from 601.71 to 102.06 (83.0\%). NeuroSafeNav reuses a
cached plan (CP) 161.12 times per episode on average. Each reuse
bypasses a new AE forward pass.

\noindent\textbf{Relative inference latency.}
The bottom panel of Fig.~\ref{fig:inference_cost} normalizes mean
logged VLM and AE latencies to their respective TIC-VLA values.
NeuroSafeNav's VLM latency is 92.7\% of the baseline, while its
logged AE latency is 12.0\% of the baseline. The AE timing
boundaries could differ across implementations. Mean worker
latency for CP reuse is 0.72\% of the logged latency of a
TIC-VLA AE forward pass.

\section{Conclusion}
\label{sec:conclusion}

We presented \ours{}, an inference-time extension of TIC-VLA that
combines metric scene grounding, cache reuse, and spatial memory
for language-guided navigation. It replans or waits within observed
free space and checks clearance and stopping feasibility during
execution. For next step, we will evaluate the framework on
a physical robot and assess its robustness to depth errors,
odometry drift, and unpredictable pedestrian motion.

\IEEEpeerreviewmaketitle


\bibliographystyle{plainnat}
\bibliography{references}

\end{document}